\documentclass[conference]{IEEEtran}
\usepackage{times}

\usepackage[numbers]{natbib}
\usepackage{multicol}
\usepackage{amsmath,amssymb,amsthm}
\usepackage{graphicx}
\usepackage{booktabs}
\usepackage{xcolor}
\usepackage[bookmarks=true]{hyperref}
\usepackage{tabularx}

\hypersetup{
  pdfauthor={Marla Eisman, Shengfan Cao, Francesco Borrelli},
  pdftitle={Efficient Online Anomaly Recovery from Memory for Robotic Systems},
  pdfsubject={Anomaly monitoring and recovery for MPC-driven robots through a certified behavior library},
  pdfkeywords={anomaly recovery; anomaly detection; model predictive control; behavior library; retrieval; certification; legged robots}
}

\newcommand{\R}{\mathbb{R}}
\newcommand{\B}{\mathcal{B}}
\newcommand{\D}{\mathcal{D}}
\newcommand{\cert}{\mathsf{C}}

\newcommand{\shengfan}[1]{#1}

\begin{document}

\title{\shengfan{Efficient Online Anomaly Recovery from Memory for Robotic Systems}}

\author{%
  Marla Eisman\textsuperscript{*}\quad
  Shengfan Cao\textsuperscript{*}\quad
  Francesco Borrelli\\
  University of California, Berkeley\\
  \textsuperscript{*}These authors contributed equally.
}
\maketitle

\begin{abstract}
Model predictive controllers (MPCs) on deployed robots rely on design-time assumptions: the state estimate is current, the reference is feasible, and the response model predicts the robot. Anomalies such as a localization lag, sensor dropout, or a weak motor break these assumptions, and many cannot be anticipated. An MPC has a finite number of tunable parts, so recovery can be written in advance as a library of behaviors, each a predefined edit to a few parameters whose values are fitted online. Recovery then reduces to detecting which assumption broke and inferring which behavior repairs it. We monitor the assumptions of localization, reference, and control with detectors calibrated on nominal operation alone. After detection, we fit the MPC's response model to a short window of data and encode the anomaly as a \emph{query}: how the model changed. The query retrieves a behavior through \emph{keys}, the stored queries of past anomalies, and the behavior is fitted, certified in closed-loop rollouts, and tried on the robot. When no key matches, the loop searches the library and remembers what worked as a new key. In simulation, the monitor detects 95\% of the runs the baseline MPC fails, with no false alarms. On every failure window where a useful behavior certifies, retrieval ranks one first, so recovery needs a single certificate check. The method recovers 45\% of the failed runs, against 13\% for refitting the full model, and cuts unsafe runs by 57\%. It stops on a quarter of the runs the baseline survives, slow degradations, unless set to continue slowly. Starting with no keys, learning alone recovers up to 43\%, nearly matching seed keys. Hardware experiments will follow in the final submission.
\end{abstract}

\IEEEpeerreviewmaketitle

\section{Introduction}

A model predictive controller (MPC) is only as reliable as its state estimate, its reference, and its \emph{response model}, which predicts how the robot responds to commands.
Its constraint satisfaction rests on \emph{assumptions} about each: that the state estimate is current and consistent with its prediction, that the reference is current, continuous, and feasible, and that the response model predicts the robot with the identified gain and delay. Each assumption bounds an error by the margin the formulation was tuned for.

\shengfan{We consider an \emph{anomaly} to be}
a change in the actuators, sensors, reference, or environment that breaks an 
\shengfan{operating condition assumed at design time. If not addressed promptly, it can lead to constraint violations and reduced performance in closed loop.}
Classical fault-tolerant control handles this with a bank of anticipated fault models and a reconfiguration rule for each~\cite{blanke2016diagnosis}, and robust and adaptive MPC widen the set of plants one formulation tolerates, at the price of conservatism~\cite{kohler2021robust}.
\shengfan{In addition, real-world deployment may introduce anomalies that were not anticipated during design.}

\shengfan{We define a \emph{behavior} as} 
\shengfan{a predefined edit to a few operating parameters of the robotic system, with values fitted online.}
An MPC has a finite number of tunable parts, each acting on the error that one of the assumptions above bounds, so the behaviors
\shengfan{live in a low-dimensional space}
and can be
\shengfan{predefined.} %
Recovery then reduces to detecting which assumption has broken and inferring which behavior \shengfan{best addresses} 
it.

\begin{figure}[t]
\centering
\includegraphics[width=0.85\columnwidth]{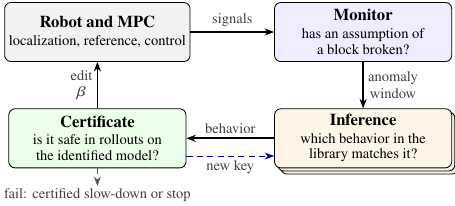}
\caption{Overview. The monitor tests the assumptions of the robot's stack, inference picks the behavior that matches the anomaly, and the certificate checks it in rollouts.}
\label{fig:overview}
\end{figure}
Fig.~\ref{fig:overview} shows the proposed recovery loop.
An anomaly monitor reads signals 
\shengfan{from the robotic system's autonomy stack,}
with one detector per assumption calibrated on nominal operation, and an envelope over all detector scores.
When it fires, 
\shengfan{we collect additional diagnostic data, encode them, and compare them against similarly encoded signals from previous anomalies, called \emph{keys}, each pointing to the behavior that recovered from it; \emph{seed keys} are written in advance. We then apply the best-matching behavior once it is certified in closed-loop rollouts, and re-diagnose.
This repeats until the monitor is quiet, or until no behavior applies and the robot slows or stops.}
\shengfan{If no key matches, we search the library and store the anomaly's encoding as a \emph{learned key} of the behavior that worked, so a similar anomaly later skips the search.}
\shengfan{This lets the robot adapt to new anomalies beyond a fixed reconfiguration rule.}

Our contributions are:
(i) an anomaly monitor for MPC-driven robots that tests the assumptions of localization, reference, and control against their nominal statistics, with a reflex that collects data after detection (Sec.~\ref{sec:monitor});
(ii) an inference step that expresses the anomaly as a change in the 
\shengfan{dynamics model}
and maps it to a certified behavior through the keys of past anomalies, with a search that learns new keys where the robot would otherwise stop (Sec.~\ref{sec:inference});
(iii) simulation evidence that the monitor detects nearly every run the baseline MPC fails, that seed keys rank a useful behavior first, and that keys learned from no anomaly data nearly match them (Sec.~\ref{sec:experiments}).

\section{Problem Formulation}\label{sec:problem}
\subsection{System and Model Class}
The robot operates through three blocks: \emph{localization} estimates the state $x_t\in\R^{n_x}$ from measurements, \emph{reference} produces the
reference $r_t$, and \emph{control} computes the input $u_t\in\R^{n_u}$.
The robot must satisfy constraints $x_t\in\mathcal X$ and $u_t\in\mathcal U$ at all times.
Its dynamics are
\begin{equation}\label{eq:true}
x_{t+1}=f(x_t,y_t),\quad y_t=g_\phi(u_t,\eta_t),\quad \eta_{t+1}=f_\eta(\eta_t,u_t).
\end{equation}
The first equation is the known part of the dynamics, such as kinematics, driven by the response $y_t\in\R^{n_y}$. The hidden state $\eta_t$ holds the unmodeled dynamics $f_\eta$, such as delays, motor dynamics, the locomotion policy, and contacts.

The unknown parameter $\phi$ describes the actuators, the command path, the sensors, the reference, and the environment. Anomalies in the actuators, the command path, or the environment change $g_\phi$ and $f_\eta$; anomalies in localization or the reference corrupt the state estimate $\hat x_t$ or the reference $r_t$.

The controller cannot observe $\eta_t$, but it knows the command history $(u_{t-1},\dots,u_{t-\bar d})$. We assume $f_\eta$ is primarily a pure delay by an unknown number of steps $d$, and therefore model
the response as a function of the delayed command alone, $y_t\approx\bar g_\phi(u_{t-d})$. We expand this function around zero command,
\begin{equation}\label{eq:model}
\hat y_t=\Theta\,\psi_t,\quad \psi_t=\big(1,\ u_{t-d},\ w(u_{t-d})\big)\in\R^{1+n_u+m},
\end{equation}
with $\Theta=[\,b\ \ G\ \ W\,]\in\R^{n_y\times(1+n_u+m)}$ and $n_y=n_u$.
Each order of the expansion corresponds to parameters in $\Theta$ for a different kind of anomaly. The zeroth-order term is the bias $b=\bar g_\phi(0)$, the response with no command, which a steady push or wind shifts. The first-order term is the gain $G=\partial \bar g_\phi/\partial u\,(0)$, the size of each command's response, which a weak motor lowers. Higher-order terms enter only as features $w:\R^{n_u}\to\R^m$ with weights $W$ that a behavior adds, such as the product of the forward and turning commands, which captures sliding in turns.

The delay $d\in\{0,\dots,\bar d\}$ selects which command forms the regressor, so for each $d$ the model is linear in $\Theta$ and fitted by least squares.
With $f$ and the features linearized around the previous plan, problem~\eqref{eq:ocp} below is a quadratic program.

\subsection{MPC and Behavior Vector}
At every step the controller solves
  \begin{equation}\label{eq:ocp}
  \begin{aligned}
  \min_{u_{0:N-1},\,s\ge0}\ &\textstyle\sum_{k=0}^{N-1}\ell_\beta(x_k-r_k,u_k)+V_\beta(x_N-r_N)+c_s s\\
  \text{s.t.}\ & x_0=\hat x_t,\quad u_k\in\mathcal U_\beta,\quad \mathrm{dist}(x_{k+1},\mathcal X_\beta)\le s,\\
  & x_{k+1}=f\big(x_k,\Theta_\beta\psi_k+\hat b_k\big),\quad k=0,\dots,N-1,
  \end{aligned}
  \end{equation}
over a horizon of $N$ steps and applies the first input $u_0$. Here $x_k,u_k,r_k$ are predictions $k$ steps ahead, $\Theta_\beta$ is the model in $\beta$ (below), and $\mathrm{dist}$ is the distance to a set. The costs $\ell_\beta$ and $V_\beta$ penalize tracking error, deviation from the feedforward input $u^{\rm ff}_k=G^{-1}(y^{\rm r}_k-b)$, the command the model says produces the response $y^{\rm r}_k$ that tracks the reference exactly, and the change in input between steps. The sets $\mathcal U_\beta\subseteq\mathcal U$ and $\mathcal X_\beta\subseteq\mathcal X$ bound the input and the state, and the slack $s$ allows a small state violation at a high cost $c_s$. For $k<d$, $\psi_k$ uses commands already sent, and $\hat b_k$ is an optional offset estimate from a disturbance observer.

Problem~\eqref{eq:ocp} depends on the bounded \emph{behavior vector} $\beta\in\B$, which collects every parameter the robot can run with: the model ($\Theta$, $d$, features $w$, and the noise level $\sigma_c$ of each response channel $c$), the compensators (Smith predictor, disturbance observer, velocity filter), the cost weights, the constraints ($\mathcal U_\beta$, $\mathcal X_\beta$), \shengfan{the prediction horizon} ($N$), and the settings of the reference and localization blocks.
We denote by $\pi_\beta$ the control policy that solves~\eqref{eq:ocp} with $\beta$, and by $\beta_{\rm cur}$ the vector in use when an anomaly is detected, with model $\Theta_{\rm cur}$ and delay $d_{\rm cur}$. An \emph{edit} changes entries of $\beta$. 
The bounds of $\B$ are \shengfan{restricted by the robot's input and physical limits.}
Stopping is also expressible in $\B$: a vector whose reference comes to rest a set distance along the path. We assume that if an anomaly can be recovered from at all, a vector in $\B$ recovers from it or brings the robot to a certified safe state.

\subsection{Recovery as Monitoring and Inference}
The anomaly $\phi$ is not observed directly. It appears only through the errors of the three blocks, namely the residual $\varepsilon_t=\tilde y_t-\Theta_{\rm cur}\psi_t$ of the response model, where $\tilde y_t$ is the response reconstructed from state measurements and $\psi_t$ uses the delay $d_{\rm cur}$, the inconsistency of $\hat x_t$ with its own prediction, and the infeasibility or discontinuity of $r_t$. On the nominal robot, each error stays within a range set by noise. Recovery has two parts. \emph{Monitoring} opens an \emph{event} when a statistic of these errors leaves its nominal range, that is, when an assumption breaks. \emph{Inference} uses a window $\D$ of the $n$ commands and measured responses recorded after detection to select the behavior most suited for the anomaly from a fixed library. Applied to the window, a behavior $h$ returns an edited vector $h(\D)\in\B$, and a certificate $\cert(\beta,\D)\in\{0,1\}$ decides whether a vector
$\beta$ may be deployed. We call a behavior \emph{useful} if it certifies, is not a stop, and does better than $\beta_{\rm cur}$. The goal is to detect the anomaly quickly and reliably, and then to find a useful behavior with as few certificate evaluations as possible.

\begin{figure*}[t]
  \centering
  \includegraphics[width=\textwidth]{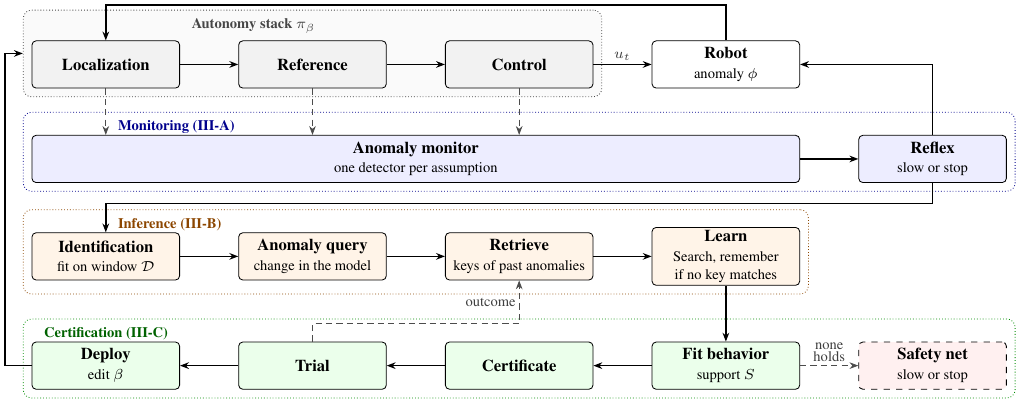}
  \caption{The recovery loop for one anomaly event. Each outcome updates the library; if no behavior holds, the safety net continues at a certified speed or stops the robot.}
  \label{fig:loop}
  \end{figure*}
\section{Method}\label{sec:method}

Fig.~\ref{fig:loop} shows the steps of one anomaly event.
The monitor opens an event when an assumption breaks, and a reflex slows or stops the robot while a short window of data is recorded (Sec.~\ref{sec:monitor}).
Inference describes the anomaly by a query, the change in the response model, and retrieves behaviors through keys, or searches the library when no key matches (Sec.~\ref{sec:inference}).
Each candidate is fitted, certified, and deployed for a short \emph{trial}, and \emph{holds} if it passes (Sec.~\ref{sec:cert}). Every outcome updates the library. If none holds, a \emph{safety net} continues unedited at a certified speed or stops the robot.

\begin{table}[t]
\caption{The behavior library.}\label{tab:behaviors}
\centering\footnotesize
\setlength{\tabcolsep}{4pt}
\begin{tabularx}{\columnwidth}{@{}lXl@{}}
\toprule
Behavior & Re-fits $S$ ($|S|$) & Mechanism\\
\midrule
gain refit & gain $G$, bias $b$ (12) & gains\\
delay compensation & delay $d$ (1) & delay\\
disturbance observer & bias $b$ (3) & offset\\
slide term & weight of $u^xu^\omega$ (3) & unmodeled response\\
noise robust & noise level $\sigma_c$ (3) & noisy response\\
sensing fallback & none & lost velocity\\
re-anchor odometry & pose offset (2) & pose jump\\
reject reference jump & none & reference jump\\
\bottomrule
\end{tabularx}
\end{table}

\subsection{Anomaly Monitoring}\label{sec:monitor}
A monitor is specified by what the controller assumes rather than by which anomalies are expected, so it can be written before any behavior exists. It should cover every assumption, react quickly, avoid false alarms, and name the one that broke.

\subsubsection{One detector per assumption} Each assumption is tested by detectors on the error it bounds: the age and jumps of the state estimate and of the reference, the size and mean of the residual $\varepsilon_t$ and whether another delay explains it better, and the health of the solve, such as slack, saturation, and solver failure. The detector that fires names the assumption that broke.

\subsubsection{Calibration on nominal operation} Each score is scaled so that 1 is its threshold, set from nominal driving alone, so the monitor needs no example of an anomaly. A score must stay above 1 for a short time before its detector fires.

\subsubsection{Joint envelope} Anomalies that no single detector targets often move several scores a little at once. An \emph{envelope} detector therefore tests the vector $q_t$ of all other scores jointly, through its distance $(q_t-\mu_0)^\top\Sigma_0^{-1}(q_t-\mu_0)$ from the mean $\mu_0$ and covariance $\Sigma_0$ of nominal driving, Hotelling's $T^2$ statistic of process monitoring~\cite{qin2003statistical}.

The first detector to fire opens an event, and a \emph{reflex} acts until a behavior is selected. It holds or stops the robot when the tracked error cannot be trusted or a constraint is near. Otherwise it slows the robot and adds a small excitation signal to the command so that the window identifies the anomaly.

\subsection{Anomaly Inference}\label{sec:inference}
\subsubsection{Identification}
After detection, the loop records a short window of data and fits the response model~\eqref{eq:model} by least squares for each delay $d\le\bar d$, keeping the best. This gives $\hat\Theta$, $\hat d$, and the noise level $\hat\sigma_c$ of each channel, which form the query and the values a behavior re-fits, and the covariance $\hat\Sigma$ of $\hat\Theta$, from which the certificate samples rollout models.

\subsubsection{Anomaly query}
The query $z\in\R^{53}$ records the effect of $\phi$ on the autonomy stack, describing the anomaly by how the model must change to fit the window rather than by what caused it. It holds the change $\hat\Theta-\Theta_{\rm cur}$, the change in delay and noise, the correlation of the residual with candidate features, the peak detector scores, and summary statistics of the three blocks. Each entry is whitened on nominal windows, and $\tilde z=z/\|z\|$ keeps only the direction of the change, so different values of $\phi$ that move the model the same way give nearly the same $\tilde z$, so one anomaly's behavior serves another.

\subsubsection{Behavior library}

A behavior re-fits a few entries of $\beta$, its \emph{support} $S$, and may switch on a compensator or lower the speed (Table~\ref{tab:behaviors}). Each targets one \emph{mechanism}, a way the model or the stack has changed: noise robust filters the measured velocity, sensing fallback replaces it with the model's, and the disturbance observer tracks the bias online through $\hat b_k$. The library is frozen in advance, and what it learns is which behavior fixes which anomaly.

\subsubsection{Retrieval with keys}\label{sec:retrieval}
A \emph{key} $\tilde k_i$ is the normalized query of a past anomaly, stored with the behavior that held on it: a \emph{seed key} is recorded in advance, and a \emph{learned key} by search (Sec.~\ref{sec:learn}). The similarity of the query to key $\tilde k_i$ is the cosine $\kappa_i=\tilde z^\top\tilde k_i$. Every key with similarity over a threshold ($0.85$) votes for its behavior with weight $e^{(\kappa_i-\kappa_{\max})/\tau}$, where $\kappa_{\max}$ is the highest similarity and $\tau$ a small temperature, so keys far from the closest one count little. A behavior's score is the sum of its votes times its success rate $(\mathrm{wins}+1)/(\mathrm{uses}+2)$. Behaviors are tried in order of score, each fitted (Sec.~\ref{sec:fit}), certified, and tried (Sec.~\ref{sec:cert}), with three outcomes.
\begin{itemize}
\item \emph{Certificate fails.} It counts a use; the next is tried.
\item \emph{Trial fails.} The edit is undone, the behavior counts a use, and the query is stored as its \emph{failure key}.
\item \emph{Trial passes.} The behavior holds; if the run completes, it counts a use and a win.
\end{itemize}
If the monitor still fires after a behavior holds, the loop re-diagnoses and applies the next behavior on top of the deployed vector, so behaviors for several mechanisms stack.

\subsubsection{Search and learning}\label{sec:learn}
When no key is similar enough, search tries all behaviors one at a time in order of their success rate, with those whose failure keys are similar to the query last. The outcomes are the same. When a behavior found by search holds and the run completes, it \emph{remembers} the query as a new learned key, merged with a near-identical key of that behavior, so the next similar anomaly skips the search.

\subsubsection{Fitting a behavior}\label{sec:fit}
Inference decides what to adjust, and the fit decides how much. The proposed vector $\beta=h(\D)$ is $\beta_{\rm cur}$ with the behavior applied and its support re-fitted by
\begin{equation}\label{eq:bind}
\Theta_h=\arg\min_{\Theta}\ \textstyle\sum_{t}\|\tilde y_t-\Theta\psi_t\|^2\ \ \text{s.t.}\ \
\Theta_{S^c}=(\Theta_{\mathrm{cur}})_{S^c},
\end{equation}
where only the entries in $S$ may change. Since the model is linear in $\Theta$, \eqref{eq:bind} regresses the residual $\varepsilon_t$ on the regressors of the support, so the residual the monitor tests also gives the size of the change. Support entries outside $\Theta$, such as the delay or a pose offset, are set from the same window. A small support keeps the fit's variance low, and one that misses an entry the anomaly moved is rejected by the data gate (Sec.~\ref{sec:cert}).

\subsection{Certificate}\label{sec:cert}
The certificate $\cert(\beta,\D)$ applies four gates in order and rejects $\beta$ at the first failure.
\begin{enumerate}
\item \emph{Schema}: $\beta$ is within $\B$ and its gain is well conditioned.
\item \emph{Data}: the edited model fits the window as well as $\hat\Theta$.
\item \emph{OCP}: \eqref{eq:ocp} under $\beta$ is feasible at the current state.
\item \emph{Closed loop}: $\pi_\beta$ is simulated $n_r=40$ times for $T=5$\,s of the reference, on models drawn from the fit and $\hat\Sigma$. Every rollout must
satisfy the constraints with a small margin and make progress.
\end{enumerate}

The certificate is a sampled check, not a guarantee: for localization or reference anomalies, its rollouts take the behavior's own correction as the truth.
During its \emph{trial}, at reduced speed, a certified behavior is undone if any detector rises above its peak earlier in the event.
\section{Experiments}\label{sec:experiments}

\begin{figure*}[t]
\centering
\includegraphics[width=\textwidth]{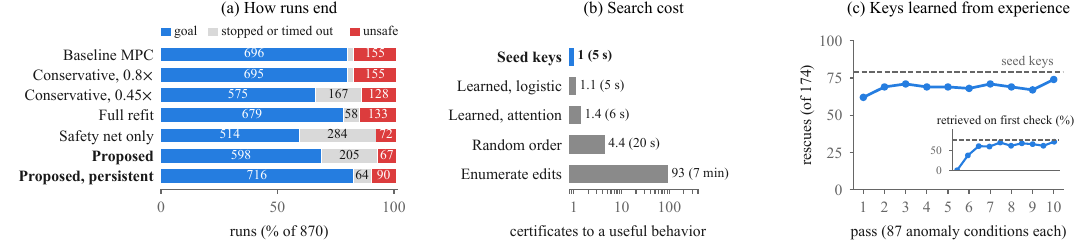}
\caption{Results over 870 runs. (a) How each run ends for each method. (b) Mean number of certificate checks before a useful behavior is found. (c) Rescues when the library starts with no keys.}
\label{fig:results}
\end{figure*}

\subsection{Setup}
A wheeled-legged quadruped (Unitree Go2-W) follows a 17.5\,m closed path inside a corridor of half-width $\bar e^y=0.3$\,m at up to 0.7\,m/s.
A learned locomotion policy~\cite{fan-ziqi2024robot_lab} tracks the body-velocity command $u=(u^x,u^y,u^\omega)$ (forward, sideways, turning) that the MPC sends every $\Delta t=0.1$\,s.
The MPC's state $x=(e^y,e^h,v)$ holds the lateral and heading errors to the path and the body velocity, its constraint is the corridor $\mathcal X=\{|e^y|\le \bar e^y\}$, and it plans $N=20$ steps ahead, solved by qpOASES~\cite{ferreau2014qpoases} in about 2\,ms.
The robot is simulated in MuJoCo~\cite{todorov2012mujoco} with a response calibrated to the real robot.

We inject 29 anomaly families covering localization, the reference, the actuators, the command path, and the environment, each at three severities up to the robot's physical limit and with ten seeds, for 870 runs of two laps, the same for every method.
Unless stated otherwise, the proposed method begins with the eight behaviors and 28 seed keys recorded on 11 of the families; keys and threshold come from separate runs. A run ends at the \emph{goal}, \emph{unsafe} (the robot leaves the corridor or falls), or \emph{stopped} (by the safety net when nothing certifies, or by a time limit).
The baseline MPC loses 174 of the 870 runs, and a \emph{rescue} is one of these that reaches the goal.

\subsection{Detection}

\begin{figure}[t]
\centering
\includegraphics[width=\columnwidth]{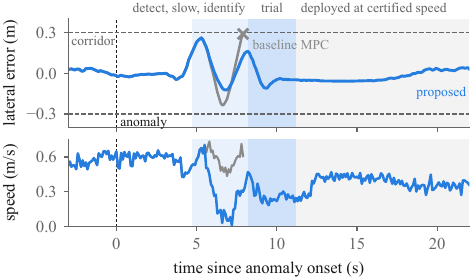}
\caption{Anomaly example. At $t=0$, 0.6\,s of latency appears. }
\label{fig:detection}
\end{figure}

The monitor detects 166 of the 174 lost runs with no false alarm in 870 runs. Localization and reference anomalies are found within 0.3\,s and response anomalies after a median of 3.9\,s, with the envelope firing first for latency and slip. The eight misses are pushes that knock the robot over within 0.3\,s. Fig.~\ref{fig:detection} follows one event through the loop.

\subsection{Recovery}
We compare with the \emph{baseline MPC} without recovery, a \emph{conservative MPC} with a larger margin from the corridor edge at $0.8\times$ or $0.45\times$ speed, and the \emph{safety net only}, with no behaviors.
The proposed method rescues 79 of the 174 lost runs and ends unsafe in 67, against 155 for the baseline MPC, while the safety net alone rescues 20 (Fig.~\ref{fig:results}a).
Rescues, out of each family's lost runs, come from rejecting the reference jump on a shifted path (21 of 30), re-anchoring after a pose jump (15 of 29), delay compensation for latency (10 of 20) and for a weak wheel with latency (10 of 20), and the safety net continuing at a certified speed under pose dropout (20 of 20). The last two have no seed keys; latency keys transfer to the compound anomaly, and learning adds 3 more under latency. Pushes, wind, and battery sag are never rescued.

\subsection{Ranking Ablation}
To test the ranking, the seed keys are replaced by \emph{random order} or by classifiers trained on which behaviors certified in 631 past events (\emph{learned logistic} and \emph{learned attention}), all with search and learning disabled. Offline, each lost run is frozen at identification as a \emph{failure window}, where every behavior is certified and all 1349 simple edits of $\beta$ are \emph{enumerated}.
On the 41 offline failure windows with a useful behavior, the seed keys rank one first, so recovery costs one certificate check, about 5\,s of computation, against 1.1 and 1.4 checks for the learned classifiers, 4.4 for random order, and 93 for enumeration (Fig.~\ref{fig:results}b).
In closed loop, without learning, random order rescues 41 runs and the attention classifier 61, against 76 for the seed keys. The classifier loses 14 on a shifted path, where two behaviors certify on the same events, which is why keys record what held rather than what certified.

\subsection{Learning Ablation}
The proposed method \emph{without learning} hands the event to the safety net where it would otherwise search. A second ablation starts with \emph{no seed keys}, over ten passes of the 870 runs.
Learning replaces 38 of the 243 stops of the method without it, finishing 27 more runs and rescuing 3 more, at the cost of 11 more unsafe runs, 10 of which leave the corridor during the search.
With no seed keys, each pass uses seeds its keys have not seen: the first pass rescues 62 runs by search alone, and from the second pass the learned keys rescue 67 to 74, against 79 with the seed keys (Fig.~\ref{fig:results}c). Keys transfer only within a mechanism: offline, without the keys of an event's own family, retrieval ranks the held behavior first on 16 of 24 latency events but matches no path-shift or pose-jump event.

A large language model (Claude Sonnet 5.5) proposing edits from the same diagnosis does no better. On 70 separate offline failure windows, its first reply is certified on only 37\% with the behavior library in its prompt and 26\% without it, versus 40\% for the proposed method. It is also far slower: retrieval through the keys takes under 0.1\,ms, while each reply takes a median of 4.5\,s and about 14k tokens.

\subsection{Full Refit}
\emph{Full refit} re-fits the whole response model, with the same monitor and certificate. It rescues 22 of the 174 lost runs, all under latency (proposed: 23), and ends unsafe in 133, as a response model cannot repair localization or the reference.

\subsection{Safety}\label{sec:outcomes}
The conservative MPC ends unsafe in 155 runs at $0.8\times$ speed and 128 at $0.45\times$, since a larger margin does not help against some anomalies.
Of the proposed method's 67 unsafe runs, 8 are undetected, 44 leave the corridor before any behavior holds, and 15 follow a behavior that search found for a pose jump (Sec.~\ref{sec:cert}), 14 of them unsafe without search too. None follows a behavior retrieved through a key.
Of its 205 stops, 176 are runs the baseline MPC finishes (one more ends unsafe), mostly gradual degradations such as friction ramps, motor loss, and slip, so it reaches the goal in 598 runs against 696. The \emph{persistent} setting continues slowly instead and finishes 716 runs with the same 79 rescues, but 90 unsafe.

\section{Related Work}
Classical fault-tolerant control switches among a fixed set of models and controllers that must cover every anomaly in advance~\cite{narendra1997adaptive}. The closest work picks an anomaly from such a set and retunes a predictive controller, without checking that the result is safe~\cite{KETTUNEN20082966}. Our behaviors are re-fitted to the data, so one behavior handles an anomaly of any size, and each is checked before it acts. Damage recovery and safe tuning search for a working controller by trying candidates~\cite{cully2015robots,berkenkamp2023bayesian}; we also remember what worked, so the next similar anomaly needs no search. Reusing past solutions by similarity is the idea behind case-based reasoning~\cite{aamodt1994case}, and language-model agents grow libraries of skills~\cite{wang2023voyager}. We index behaviors by how the model changed rather than by cause, and return no match when nothing is similar.
To our knowledge, no prior method retrieves certified controller changes by how the model changed and learns new matches from its own search.

\section{Conclusion}
We cast MPC anomaly recovery as certified selection from a fixed library of behaviors re-fitted from a few seconds of data, and learn which behavior fixes which anomaly.
In simulation, it rescues 45\% of the baseline MPC's lost runs. Future work includes hardware validation and more complex anomalies.

\clearpage
\bibliographystyle{plainnat}
{\footnotesize
\bibliography{references}}

@book{blanke2016diagnosis,
  title     = {Diagnosis and Fault-Tolerant Control},
  author    = {Blanke, Mogens and Kinnaert, Michel and Lunze, Jan and Staroswiecki, Marcel},
  edition   = {3rd},
  publisher = {Springer},
  year      = {2016}
}

@article{wang2023voyager,
  title   = {Voyager: An Open-Ended Embodied Agent with Large Language Models},
  author  = {Wang, Guanzhi and Xie, Yuqi and Jiang, Yunfan and Mandlekar, Ajay and Xiao, Chaowei and Zhu, Yuke and Fan, Linxi and Anandkumar, Anima},
  journal = {Transactions on Machine Learning Research},
  year    = {2024}
}

@inproceedings{todorov2012mujoco,
  title     = {{MuJoCo}: A physics engine for model-based control},
  author    = {Todorov, Emanuel and Erez, Tom and Tassa, Yuval},
  booktitle = {IEEE/RSJ International Conference on Intelligent Robots and Systems (IROS)},
  pages     = {5026--5033},
  year      = {2012}
}

@article{ferreau2014qpoases,
  title   = {{qpOASES}: a parametric active-set algorithm for quadratic programming},
  author  = {Ferreau, Hans Joachim and Kirches, Christian and Potschka, Andreas and Bock, Hans Georg and Diehl, Moritz},
  journal = {Mathematical Programming Computation},
  volume  = {6},
  number  = {4},
  pages   = {327--363},
  year    = {2014}
}

@article{KETTUNEN20082966,
title = {An embedded fault detection, isolation and accommodation system in a model predictive controller for an industrial benchmark process},
journal = {Computers \& Chemical Engineering},
volume = {32},
number = {12},
pages = {2966-2985},
year = {2008},
issn = {0098-1354},
doi = {https://doi.org/10.1016/j.compchemeng.2008.03.011},
url = {https://www.sciencedirect.com/science/article/pii/S0098135408000550},
author = {Markus Kettunen and Ping Zhang and Sirkka-Liisa Jämsä-Jounela}
}

@misc{fan-ziqi2024robot_lab,
  author = {Ziqi Fan},
  title = {robot\_lab: {RL} Extension Library for Robots, Based on {IsaacLab}},
  howpublished = {\url{https://github.com/fan-ziqi/robot_lab}},
  year = {2024}
}

@article{narendra1997adaptive,
  author  = {Narendra, Kumpati S. and Balakrishnan, Jeyendran},
  title   = {Adaptive control using multiple models},
  journal = {IEEE Transactions on Automatic Control},
  volume  = {42}, number = {2}, pages = {171--187}, year = {1997},
  doi     = {10.1109/9.554398}
}

@article{qin2003statistical,
  author  = {Qin, S. Joe},
  title   = {Statistical process monitoring: basics and beyond},
  journal = {Journal of Chemometrics},
  volume  = {17}, number = {8--9}, pages = {480--502}, year = {2003},
  doi     = {10.1002/cem.800}
}

@article{cully2015robots,
  author  = {Cully, Antoine and Clune, Jeff and Tarapore, Danesh and Mouret, Jean-Baptiste},
  title   = {Robots that can adapt like animals},
  journal = {Nature},
  volume  = {521}, pages = {503--507}, year = {2015},
  doi     = {10.1038/nature14422}
}

@article{kohler2021robust,
  author  = {K{\"o}hler, Johannes and K{\"o}tting, Peter and Soloperto, Raffaele and Allg{\"o}wer, Frank and M{\"u}ller, Matthias A.},
  title   = {A robust adaptive model predictive control framework for nonlinear uncertain systems},
  journal = {International Journal of Robust and Nonlinear Control},
  volume  = {31}, number = {18}, pages = {8725--8749}, year = {2021}
}

@article{berkenkamp2023bayesian,
  author  = {Berkenkamp, Felix and Krause, Andreas and Schoellig, Angela P.},
  title   = {Bayesian optimization with safety constraints: Safe and automatic parameter tuning in robotics},
  journal = {Machine Learning},
  year    = {2023},
  doi     = {10.1007/s10994-021-06019-1}
}

@article{aamodt1994case,
  title   = {Case-based reasoning: Foundational issues, methodological variations, and system approaches},
  author  = {Aamodt, Agnar and Plaza, Enric},
  journal = {AI Communications},
  volume  = {7},
  number  = {1},
  pages   = {39--59},
  year    = {1994}
}

\end{document}